\documentclass[lettersize,journal]{IEEEtran}
\usepackage{amsmath,amsfonts}
\usepackage{amssymb}
\usepackage{algorithmic}
\usepackage{algorithm}
\usepackage{array}
\usepackage{textcomp}
\usepackage{stfloats}
\usepackage{url}
\usepackage{bbding}
\usepackage{booktabs}
\usepackage{multirow}
\usepackage{verbatim}
\usepackage{amsmath}
\usepackage{color}
\usepackage{graphicx}
\usepackage{cite}
\usepackage{soul}
\usepackage{makecell}
\usepackage{float}
\usepackage{hyperref}
\usepackage{caption}
\usepackage{bbm}

\hypersetup{
colorlinks=true,
linkcolor=red,
citecolor=green
}
\usepackage{graphicx}
\usepackage{subfigure}
\usepackage{xcolor}   

\begin{document}

\title{Polarized Prior Guided Diffusion Model for Underwater Image Restoration}

\author{Jiqing Zhang*, Yudong Li,  Guangyao Ju, Baocai Yin, Xianping Fu, Huibing Wang

\thanks{Jiqing Zhang, Yudong Li, Guangyao Ju, Huibing Wang, and Xianping Fu are with the Information Science and Technology College, Dalian Maritime University, Liaoning, 116026, China (email: jqz@dlmu.edu.cn; liyudong@dlmu.edu.cn; jgy@dlmu.edu.cn; huibing.wang@dlmu.edu.cn; fxp@dlmu.edu.cn).}

\thanks{Baocai Yin is with the Beijing University of Technology, Beijing, 116024, China (email: ybc@dlut.edu.cn).}

}


\maketitle
\begin{abstract}
The absorption and scattering effects in underwater environments fundamentally degrade imaging quality, typically manifesting as color distortion, diminished contrast, and detail attenuation. These challenges make it difficult for underwater image enhancement (UIE) methods based solely on RGB data to generalize effectively under complex underwater conditions, resulting in limited performance. An important insight is that polarization can suppress light scattering effects, providing reliable and distinctive features for the underwater scattering process. Constrained by the lack of high-quality paired data, most existing polarization-based UIE methods generate enhanced results by estimating imaging parameters via physically degenerate models; the reliance on strong prior assumptions limits their generalisation ability in complex scenarios. To bridge this gap, the first pixel-aligned RGB-Polarization underwater paired dataset is constructed in this work, encompassing diverse water conditions, turbidity levels, and scene compositions. Building upon this foundational dataset, we propose PGDiff, a multimodal underwater image enhancement method that utilises linear polarization as a physical prior to comprehensively restore image clarity, contrast, and color fidelity across diverse aquatic scenarios. Given the differences between the RGB and polarization modalities, we first propose a novel mutual enhancement module to fully exploit polarization cues, which boost feature representations across modalities via self- and cross-domain attention mechanisms. Furthermore, a Polarization-Guided Diffusion Module is designed to effectively integrate polarization information into the reverse diffusion process, significantly enhancing generative fidelity and structural recovery capabilities. Extensive experiments demonstrate that the proposed method surpasses state-of-the-art UIE techniques in both qualitative and quantitative evaluations. The code and dataset will be made publicly available upon acceptance.
\end{abstract}


\section{Introduction}
\label{sec:intro}
\IEEEPARstart{H}{igh-quality} underwater acquisition is crucial for human
exploration of the sea, with diverse applications in marine biology, archaeology, and underwater robotics~\cite{9359465}. However, underwater scenarios are typically complex and diverse due to the significant absorption and scattering of light caused by dissolved impurities and suspended matter~\cite{10129222}. Thus, Underwater Image Enhancement (UIE) remains a challenging ill-posed problem.

\begin{figure}
    \centering
\includegraphics[width=1\linewidth]{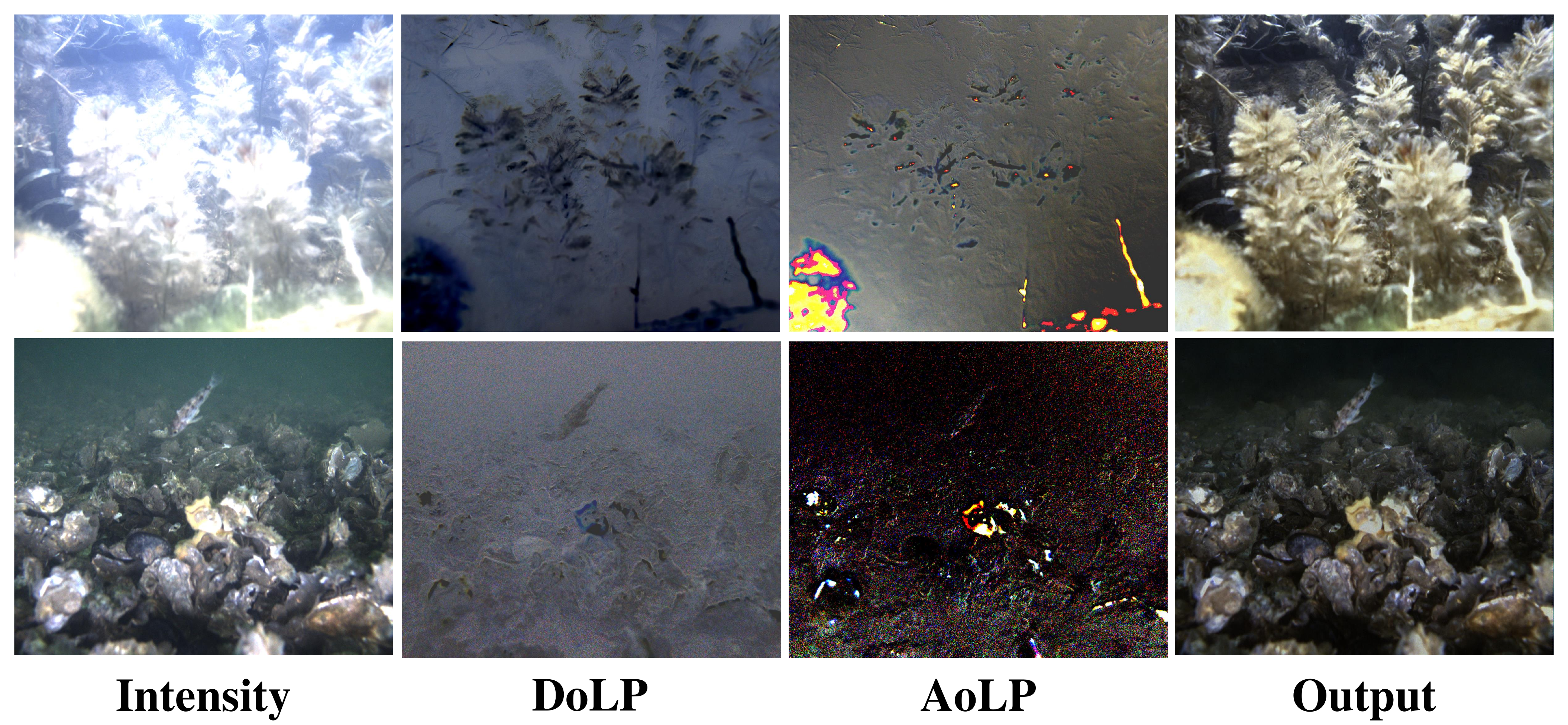}
    \caption{Polarization imaging mitigates the effects of scattered light and reveals the physical properties of objects that can contribute to robust underwater image enhancement.}
    \label{fig1_1}
\end{figure}

The predominant methods for underwater image enhancement currently rely on the RGB domain. However, RGB images exhibit limitations in reliability stemming from factors such as light scattering, absorption, and color distortion. Thus, some efforts~\cite{Shen2024U²PNet,Shen2024PDS} have been undertaken to advance underwater image enhancement by the integration of linear polarization imaging (described by the angle of polarization (AoLP) and the degree of linear polarization (DoLP)), since it can efficiently reduce scattered light interference owing to the partial polarization characteristics of scattered light. Furthermore, polarization is sensitive to the surface normal and material type of the object~\cite{LI2023107550}, thereby offering features such as shape contours and structural details that assist in image restoration. However, we observe an acute scarcity of paired RGB-Polarization datasets specifically designed for UIE; existing datasets~\cite{Shen2024U²PNet,DING2022} typically contain only low-quality underwater images lacking corresponding ground truth. Consequently, these RGB-polarization (RGB-P) multimodal methods typically employ physics-based degradation models to estimate imaging parameters for simulating underwater environments and generating enhanced images. Nevertheless, they rely on strong prior assumptions, limiting their application to diverse and complex underwater scenarios.

To bridge this critical gap, we construct the first high-fidelity, pixel-aligned RGB-Polarization underwater paired dataset, termed RGBP-UIE. 
This carefully curated dataset comprises RGB intensity images captured under four polarization angles, along with their corresponding pixel-aligned AoLP and DoLP maps. The dataset covers both controlled laboratory environments, providing reliable ground truth for supervised training, and diverse outdoor scenes, enabling the evaluation of model generalization in real-world underwater conditions. The RGBP-UIE dataset ensures comprehensive data diversity by encompassing a wide spectrum of color casts, turbidity levels, water qualities, and scene compositions.

Capitalizing on the rich and diverse supervisory signals provided by the RGBP-UIE dataset, this paper proposes a novel coarse-to-fine deep learning framework for underwater image enhancement by fusing RGB images and linear polarization cues, results are demonstrated in Figure~\ref{fig1_1}. Specifically, our approach is built on two key modules: (i) Mutual Enhancement Module (MEM). RGB offers fundamental color and texture features, while polarization cues remain unaffected by scattering and are not sensitive to areas of uneven illumination. The complementary nature of these two modalities allows them to reinforce one another, thereby enhancing the clarity and realism of underwater images. Our proposed MEM employs the self- and cross-domain attention schemes to realize that one modality contributes to the feature expression of another modality. (ii) Polarization-Guided Diffusion Module (PGDM). Diffusion models have shown exceptional performance in image synthesis and restoration tasks~\cite{luo2023image}. As uncertain noise is introduced during underwater imaging, the reverse process of the diffusion model can be regarded as a gradual removal of noise or degradation of the signal, which is very close to the physical process of underwater image enhancement. Hence, PGDM focuses on introducing polarization cues into the reverse diffusion process in a simple yet efficient manner, enhancing the generative capabilities of the network. Extensive experiments on different datasets verify that the proposed method achieves state-of-the-art performance. 

In summary, our contributions are:

$\bullet$ The first pixel-aligned RGB-P underwater paired dataset that addresses the lack of resources in underwater polarized image enhancement research, offering diversity in terms of color bias, turbidity, water quality, and composition.

$\bullet$ An effective supervised learning-based multimodal method, PGDiff, combines RGB and polarization information to enhance underwater images. By integrating polarization cues as a structural prior into the reverse diffusion process, it significantly enhances the generative fidelity and structural recovery capabilities of underwater image restoration.

$\bullet$ A novel mutual enhancement module. Leveraging RGB for fundamental color and texture features while utilizing polarization cues that are immune to scattering interference, a cross-domain attention mechanism is employed to achieve synergistic enhancement of cross-modal features.

\section{Related Works}
\subsection{Polarization}
Polarization is a fundamental property of light waves, characterized by the specific orientation of their electric fields during propagation. In natural scenes, light typically vibrates randomly across directions, following interactions such as reflection, scattering, or transmission, it can exhibit organized orientations, resulting in polarized light. This polarization behavior holds considerable potential in computer vision tasks such as 3D shape~\cite{zhu2019depth}, reflection removal~\cite{wen2021polarization}, and image restoration~\cite{zhou2021learning}.

Generally, polarization cameras record the four linear polarization states of light: $ I_{0^\circ}, I_{45^\circ}, I_{90^\circ}, \operatorname{and}I_{135^\circ} $ where $ I_x $ represents the image taken through a linear polarizer oriented at angle $x$. 
The polarization state of light can be described by the Stokes vector $S = [S_{0}, S_{1}, S_{2}, S_{3}]$, where $S_{0}$ represents the total light intensity, $S_{1}$ and $S_{2}$ describe the ratio of linear polarization to vertical polarization, and $S_{3}$ is the circular polarization power. The Stokes elements $S_{0}$, $S_{1}$ and $S_{2}$ can be calculated from the measured values $I_{0^{\circ}}$, $I_{45^{\circ}}$, $I_{90^{\circ}}$ and $I_{135^{\circ}}$:
\begin{equation}{S}=\begin{bmatrix}{S}_0\\{S}_1\\{S}_2\end{bmatrix}=\begin{bmatrix}(I_{0^\circ}+I_{90^\circ}+I_{45^\circ}+I_{135^\circ})/4\\(I_{0^\circ}-I_{90^\circ})/2\\(I_{45^\circ}-I_{135^\circ})/2\end{bmatrix}.\end{equation}

The degree of linear polarization (DoLP) and angle of linear polarization (AoLP) are then formally defined as:
\begin{equation}{DoLP}=\frac{\sqrt{S_1^2+S_2^2}}{S_0},\quad{AoLP}=\frac{1}{2}\arctan\biggl(\frac{S_2}{S_1}\biggr).\end{equation}

\subsection{Underwater Image Enhancement}
Recent advancements in RGB-based underwater image enhancement methods can be classified into three categories: (i) Physical model-based approaches~\cite{11146596} employ the underwater imaging mechanism and physical property priors to construct underwater enhanced models; (ii) Model-free methods~\cite{10462541,10814077} typically adjust image pixel values directly to enhance the color and visibility of underwater images; (iii) Deep learning-based methods~\cite{zhao2024wavelet,9547730,10319078} employ neural networks to identify complex patterns and transformations within extensive datasets, facilitating automated enhancements that adjust to diverse underwater conditions.

Compared with conventional RGB-based approaches, a few attempts have
been made at RGB-P multimodal underwater enhancement, primarily emphasizing traditional techniques~\cite{li2022polarimetric,Shen2024PDS}. However, these methods rely on hand-crafted strategies and are limited to specific and pre-defined situations. Although Shen \textit{et al.}~\cite{Shen2024U²PNet} proposed an unsupervised network for learning parameters related to light intensity and scattering, it fundamentally relies on conventional physical prior-based methods for enhancement. Exploring the application of deep learning's modeling capabilities for RGB-P underwater enhancement remains valuable. In this paper, we present a novel mutual enhancement mechanism that integrates RGB and polarization modalities, alongside a polarization cue-guided diffusion mechanism to improve the effectiveness of UIE. Furthermore, we collect RGB-P underwater multimodal datasets in both laboratory and real-world settings to train our proposed network and to illustrate its generalization capabilities.

\subsection{Diffusion Model}
The diffusion model is a deep generative model comprising two stages: a forward diffusion stage and a reverse diffusion stage, which can be categorized into three subtypes: (i) Denoising diffusion probabilistic models (DDPMs)~\cite{ho2020denoising} are latent variable models that utilize latent variables for the estimation of probability distributions; (ii) Noise conditioned score networks (NCSNs)~\cite{song2019generative} are score-based generative model frameworks that first estimate gradients of data densities via score matching, and then generate samples via Langevin dynamics; (iii) Stochastic differential equations (SDEs)~\cite{song2020score} explore continuous distributions that evolve over time according to a diffusion process. The impressive generative ability has facilitated the diffusion model to be successfully applied to various image restoration tasks, including image super-resolution reconstruction, inpainting~\cite{lugmayr2022repaint}, etc. Although works~\cite{tang2023underwater,zhao2024wavelet} have introduced diffusion mechanisms for underwater image enhancement tasks,  they are closely coupled with the conventional RGB single modality, rendering them inadequate for RGB-P enhancement. Therefore,  we concentrate on incorporating polarization cues into the diffusion process to assist in the enhancement of low-quality underwater images.

\section{Dataset}
\begin{figure*}
    \centering
    \includegraphics[width=1\linewidth]{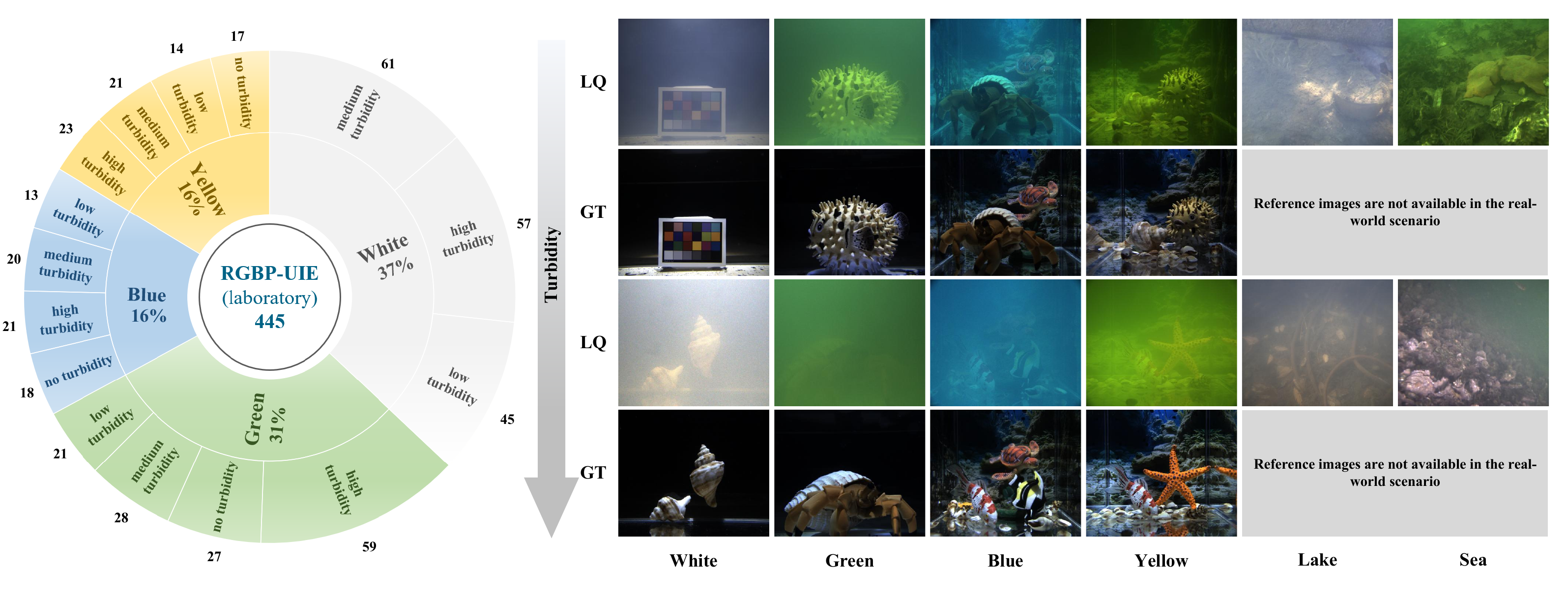}
    \caption{The laboratory scenario in our dataset has a wide variation in color casts and turbidity. Numbers represent the count at each concentration, while percentages show the proportion of different color cast scenarios.}
    \label{fig3_1}
\end{figure*}

We introduce the first RGB-P multimodal dataset to facilitate supervised learning for UIE tasks. The dataset comprises 445 laboratory scenarios featuring diverse turbidity and color casts, as shown in Figure~\ref{fig3_1}, demonstrating the diversity of the data. Moreover, 200 real scenarios are collected from offshore areas and freshwater lakes based on different water quality and composition. Despite works~\cite{Shen2024U²PNet,DING2022} gathering varying quantities of RGB-P underwater images, they lack ground truth or are not open source, constraining community development.

Our dataset was collected using a polarization camera (LUCID, TRI050S), which is equipped with a Sony IMX250MZR CMOS polarization sensor for data acquisition. This enables the capture of four images with different polarization states in a single shot, particularly effective in scenes with significant dynamic changes. The camera processes these four directions (\textit{i.e.}, 0$^\circ$, 45$^\circ$, 90$^\circ$, and 135$^\circ$) in real-time through filters and outputs the light intensity and linear polarization information for each pixel at a resolution of 1024$\times$1224. To obtain clear ground truth and degraded underwater image pairs, we first capture RGB-P data in a controlled indoor simulated environment. Specifically, we utilize the images captured in the transparent water of the tank as ground truth. To replicate underwater phenomena like light absorption and scatter, we introduce inks of various colors (\textit{i.e.}, green, blue, and yellow) and concentrated milk (\textit{i.e.}, 5-10$ml$) into clear water to obtain diverse low-quality RGB and polarization modalities. Besides, we further collect real-world datasets at various underwater depths near the shore and in freshwater lakes, confirming the feasibility of translating simulation into reality.

\section{Method}
\begin{figure*}
    \centering
    \includegraphics[width=1\linewidth]{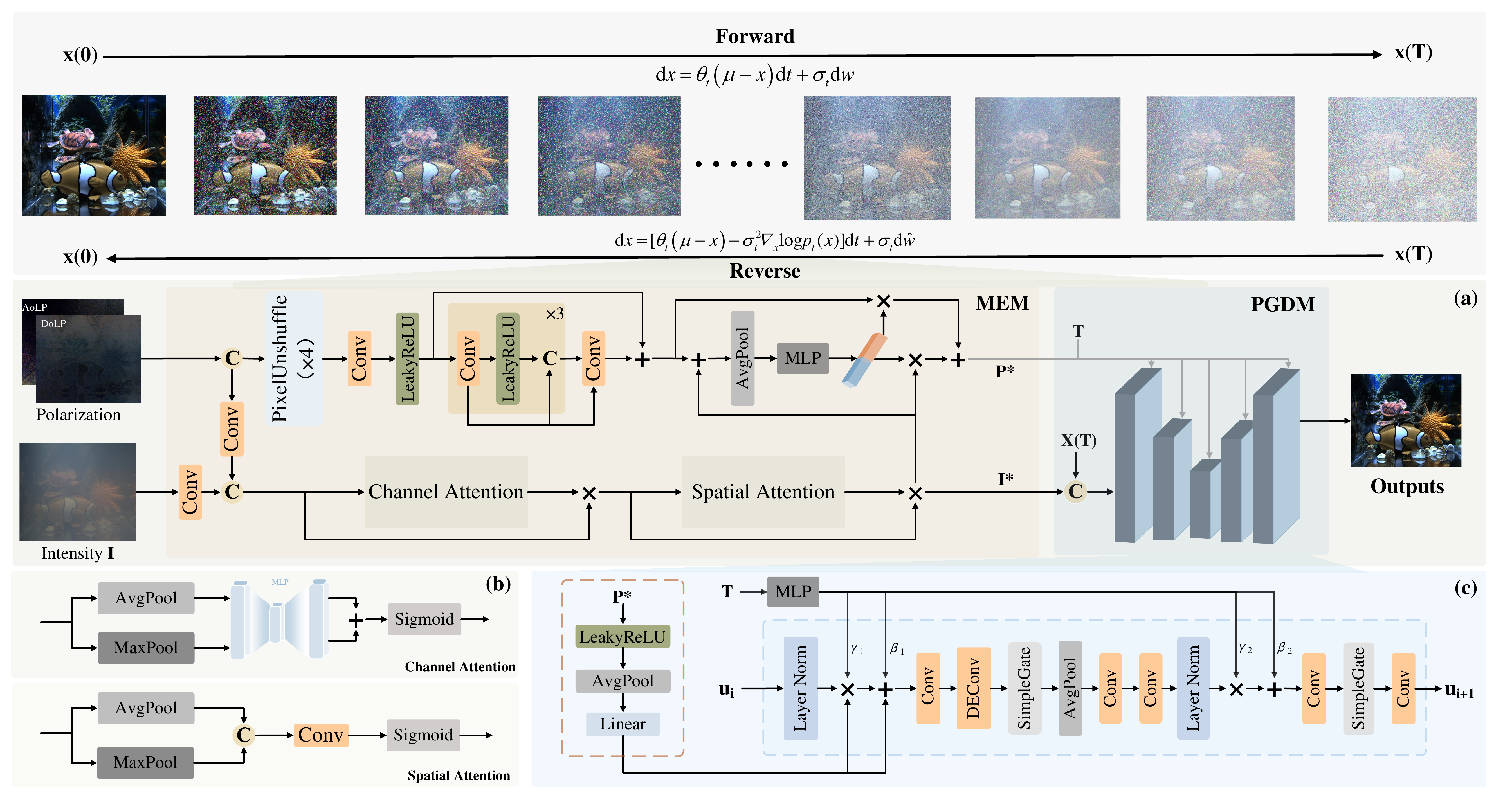}
    \caption{Overall framework. (a) Illustrates the reverse diffusion process. (b) Demonstrates the channel attention and spatial attention architectures in the self-attention scheme. (c) PGDM’s U-Net-based noise predictor. The intensity map, $AoLP$, and $DoLP$ are input to the Mutual Enhancement Module (MEM) to fuse the polarization information and RGB information. Subsequently, the denoising network is fed with the $I^*$ and the degradation map $x_{\tau}$ obtained from the forward diffusion stage. $P^*$ is used to guide the denoising network to restore the image.}
    \label{fig4_1}
\end{figure*}

\subsection{Overview}
Figure~\ref{fig4_1} illustrates the overall architecture of our approach, which employs a widely recognized mean-reverting SDE-based diffusion framework~\cite{luo2023image}.  This framework consists of two stages: (i) the forward stage uses SDE to diffuse the image into a degraded image with a noise distribution; (ii) the reverse stage generates samples by learning and simulating the corresponding reverse-time SDE. The objective is to train a neural network to estimate the score function of the noisy data distribution~\cite{song2020score}.\\

\noindent {\bf{Forward Diffusion Stage.}}
The forward diffusion process involves converting a high-quality underwater image into a noise-ridden low-quality image:
\begin{equation}
    dx=\theta_{t}(\mu-x)dt+\sigma_{t}dw,
    \label{eq3}
\end{equation}
where $\mu$ is a low-quality image; $\theta_{t}$ and $\sigma_{t}$ are two parameters that change over time and control the speed of mean reversion and random fluctuations, respectively; $w$ refers to a standard Wiener process. Given $x_{0}$ and $t\in[0,T]$, the corresponding state $x_{t}$ at an intermediate time $t$ can be strictly expressed using the closed-form solution of Eq.~\eqref{eq3}:
\begin{equation}
    x_t=\mu+\left(x_0-\mu\right)\mathrm{e}^{-\bar{\theta}_t}+\int_0^t\sigma_z\mathrm{e}^{-\bar{\theta}_t}\mathrm{d}w(z),
\end{equation}
where $\bar{\theta}_{t}=\int_{0}^{t}\theta_{z} \mathrm{d}z$. In this case, $x_{t}$ follows a Gaussian probability distribution $p_{t}(x)$:
\begin{equation}
    x_{t}\sim p_{t}(x)=N(x_{t}\mid m_{t},\nu_{t}),
\end{equation}
where $m_t=\mu+(x_0-\mu)e^{-\bar{\theta}_t}$ is the mean and $\nu_t=\lambda^2(1-\mathrm{e}^{-2\bar{\theta}_t})$ is the variance. It can be seen that as $t$ increases, the mean $m_t$ and variance $\nu_t$ converge to $\mu$ and $\lambda^2$, respectively. Therefore, $x_{T}$ can be approximated as a combination of a low-quality image and pure Gaussian noise.\\

\noindent {\bf{Reverse Diffusion Stage.}}
We introduce polarization cues into the reverse process to enhance the model's generative capacity and forecast high-quality images that align with human perception. The reverse diffusion process is expressed as follows:
\begin{align}
    dx=\biggl[\theta_t(\mu-x)&-\sigma_t^2\nabla_x\log p_t(x)\biggr]dt+\sigma_td\hat{w}, \label{eq6}\\
    \nabla_x\log p_t(x)&=-\frac{x_t-m_t(x)}{v_t},
\end{align}
where $d\hat{w}$ denotes the inverse time-varying process. $\nabla_{x}\log p_{t}(x)$ is the ground truth score at the inference stage. Following~\cite{luo2023image}, we
reparameterize $x_{t}$ as $m_t(x)+\sqrt{\nu_t}\epsilon_t$, where $\epsilon_{t}\sim\mathcal{N}(0,I)$ is the standard Gaussian noise. Then $\nabla_{x}\log p_{t}(x)=-(\epsilon_{t} / \sqrt{\nu_{t}} )$.

To estimate the noise $\epsilon_{t}$,  we propose a conditional time-dependent neural network with inputs comprising the state $x_T$, low-quality RGB condition $I$, angle of linear polarization condition $A$, degree of linear polarization condition $D$, and time $T$. Specifically, we first present a Mutual Enhancement Module (MEM) that leverages the complementarity of RGB and polarization modalities to execute preliminary enhancement on both modalities. The process is defined as:
\begin{equation}
    I^*, P^* = MEM(I, A, D),
\end{equation}
where $I^*$ and $P^*$ represent the enhanced RGB image and polarization features, respectively. Next, the Polarization-Guided Diffusion Module (PGDM) is developed to incorporate $I^*$ and $P^*$ into the prediction noise:
\begin{equation}
    \bar{\epsilon}_{t}= PGDM(x_{T},I^*, P^*, T).
\end{equation}

Using Eq.~\eqref{eq6}, $dx_i$ can be obtained from the predicted noise $\bar{\epsilon}_t$, and then $x_{i-1}$ can be calculated through $x_i-dx_i$. The Manhattan distance between $x_{i-1}$ and the maximum likelihood estimate of the optimum reversing solution $x_{i-1}^*$ is calculated to find the optimal solution.

\begin{figure}
    \centering
    \includegraphics[width=1\linewidth]{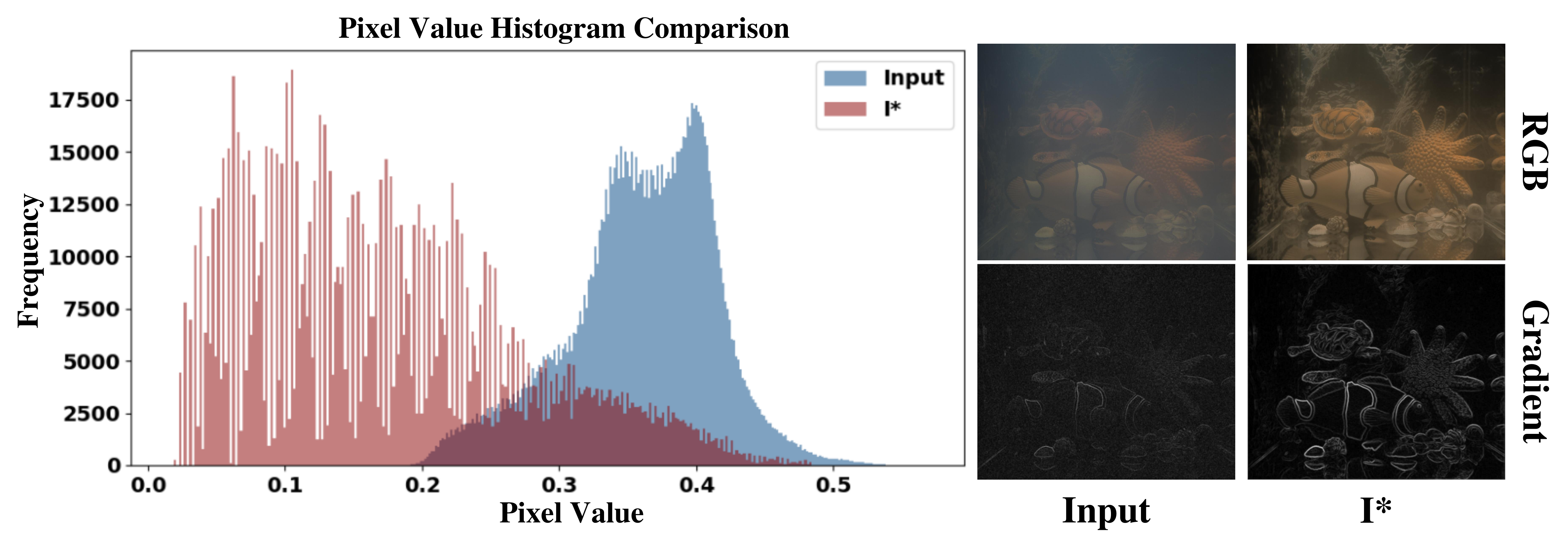}
    \caption{Comparison of input and $I^*$ in terms of RGB map, gradient map, and pixel distribution.}
    \label{fig4_2}
\end{figure}

\subsection{Mutual Enhancement Module}
Our MEM aims to enable one modality to contribute to the feature representation of another modality through self- and cross-attention schemes. Simply fusing the different modalities directly may result in loss or conflict of important information. Inspired by the design of the CBAM~\cite{woo2018cbam} architecture and leveraging the textural information provided by polarization, we employ channel and spatial attention mechanisms to enable the network to selectively suppress specific features and spatially restore degraded structural boundaries, achieving preliminary enhancements on the RGB modality:
\begin{equation} 
I^* = \mathcal{A}_s(\mathcal{A}_c([\mathcal{K}(I),\mathcal{K}([D, A]) ])),
\end{equation}
where $\mathcal{K}$ means the convolution layer; $[\cdot]$ denotes channel-wise concatenation. Figure~\ref{fig4_1} (b) illustrates the structures of channel attention $\mathcal{A}_c$ and spatial attention $\mathcal{A}_s$ in the self-attention scheme. To guarantee the reliability and effectiveness of the enhancement process, we supervise the coarse enhancement result $I^*$ with GT via $L_1$ loss. Figure~\ref{fig4_2} presents a visualization example of $I^*$. Compared to the input, $I^*$ corrects color casts, enhancing gradient map texture clarity. Additionally, its pixel distribution exhibits improved uniformity.

$I^*$ is in turn employed to direct the characterization of polarization data. To reduce computation requirements, we first downsample the polarization data. Then a
three-layer residual dense block~\cite{zhang2018residual}, denoted as $\mathcal{R}$, is employed to extract abundant local features $P_c$. Formally,
\begin{equation} 
P_c = \mathcal{R}(\sigma(\mathcal{K}(\Upsilon([D, A])))),
\end{equation}
where $\Upsilon$ denotes the PixelUnshuffle operation with a downsampling factor of 4; $\sigma$ is the LeakyReLU function. Due to the domain difference between the polarization cues and the RGB information, $I^*$ is employed as a reference to adjust the polarization characteristics through a cross-attention scheme:
\begin{align}
    p_1, p_2 &= \mathcal{S}^{n}(\mathcal{M}(\Theta(P_c + I^*))), \\
    P^* &= p_1 \times P_c + p_2 \times I^*,
\end{align} 
where $\mathcal{S}^n$ denotes the process of splitting the feature into $n$ segments, each containing an equal number of channels; $\mathcal{M}$ is a three-layer MLP operator with one linear input layer, one LeakyReLU activation function, and one linear output layer; $\Theta$ is average pooling operation. Here, we set $n=2$.

\subsection{Polarization-Guided Diffusion Module}
Our PGDM is constructed upon a U-Net backbone characterized by a symmetric encoder-decoder topology, illustrated in Figure~\ref{fig4_1} (c). To effectively inject the multimodal priors, each layer incorporates the continuous input $u_i$ along with guidance features derived from polarization cues $P^*$ and time $T$. Mathematically, these guidance information are:

\begin{align}
    P_g &= \mathcal{L}(\Theta(\sigma(P^*))), \\
    \gamma_1, \gamma_2, \beta_1, \beta_2 &= \mathcal{S}^n(\mathcal{M}(T)),
\end{align}
where $\mathcal{L}$ is the linear layer; $P_g$ denotes the polarization guidance; $\gamma_1$  and $\gamma_2$ are used for scaling; and $\beta_1$ and $\beta_2$ are used for feature shifting.  Here, we set $n=4$. The procedure for integrating the cues above into each layer of PGDM is outlined as follows:
\begin{align}
    u^\prime &= \gamma_1 \times (P_g \times LN(u_i) + P_g) + \beta_1, \\
    u^{\prime \prime} &= \gamma_2 \times LN(\mathcal{K}(\mathcal{K}(\Theta(\mathrm{g}(\mathcal{K}_{de}(\mathcal{K}(u^\prime))))))) +\beta_2, \\
    u_{i+1} &= \mathcal{K}(\mathrm{g}(\mathcal{K}(u^{\prime \prime}))) ,
\end{align}
where $LN$ denotes layer normalization; $\mathrm{g}$ is the SimpleGate function; $\mathcal{K}_{de}$ is the detail-enhanced convolution~\cite{chen2024dea}. Note that $u_0 = [I^*, (x_T-I)]$. The introduction of $I^*$ facilitates coarse-to-fine underwater image reconstruction. The output of the last decoder layer of U-Net is the prediction noise $\bar{\epsilon}$. 

\begin{table*}[htbp]
  \small
  \renewcommand{\arraystretch}{1.0}
  \tabcolsep=0.25cm
  \caption{Quantitative comparison of different UIE methods on RGBP-UIE(laboratory) dataset. Tr and DL indicate traditional and deep learning-based approaches. The first and second best results are highlighted in red and blue, respectively.}
  \centering
  \resizebox{0.8 \textwidth}{!}
    {
    \begin{tabular}{l|l|l|c|c|c|c|c|c}
    \hline
    & \textbf{Methods} & \textbf{Pub.'Year} & \textbf{PSNR $\uparrow$}    & \textbf{SSIM $\uparrow$}   & \textbf{UIQM $\uparrow$}    & \textbf{UCIQE $\uparrow$} & \textbf{ 
    FID $\downarrow$}    & \textbf{ LPIPS $\downarrow$} \\
    \hline
    & HLRP~\cite{zhuang2022underwater} & TIP'22 & 8.73 & 0.21 & 1.53 & \textbf{\textcolor[rgb]{ 1,  0,  0}{0.64}} & 145.43 & 0.63 \\
    & UNTV~\cite{xie2021variational} & TCSVT'22 & 15.27 & 0.31 & 1.24 & 0.55 & 109.24 & 0.57\\
    & PDPK~\cite{zhao2022polarization} & OLE'22 & 15.05 & 0.24 & 1.54 & 0.51 & 172.31 & 0.58\\
    \textbf{Tr} & WWPF~\cite{zhang2023underwater} & TCSVT'23 & 14.45 & 0.31 & 1.36 & 0.53 & 140.15 & 0.58\\
    & ICSP~\cite{hou2023non} & TCSVT'23 & 10.09 & 0.17 & 1.42  & 0.56 & 190.66 & 0.71\\
    & CBLA~\cite{jha2024cbla} & TIM'24 & 10.95 & 0.27 & 1.32 & 0.55 & 135.79 & 0.63\\\hline
    & Ucolor~\cite{li2021underwater} & TIP'21 & 17.59 & 0.55 & 1.08 & 0.51 & 157.96 & 0.49\\
    & PUIE-Net~\cite{fu2022uncertainty} & ECCV'22 & 17.59 & 0.42 & 1.11 & 0.51 & \textbf{\textcolor[rgb]{0,  0, 1}{76.81}} & 0.49\\
    & U-shape~\cite{peng2023u} & TIP'23 & 12.73 & 0.21 & 0.71 & 0.45 & 266.9 & 0.55\\
    & Semi-UIR~\cite{huang2023contrastive} & CVPR'23 & 18.44 & 0.57 & \textbf{\textcolor[rgb]{0,0,1}{1.56}} & 0.51 & 126.94 & \textbf{\textcolor[rgb]{1,0,0}{0.34}}\\
    \textbf{DL} & DM\_underwater~\cite{tang2023underwater} & ACMM'23 & 10.74 & 0.08 & 1.53 & 0.49 & 261.2 & 0.69\\
    & CCMSRNet~\cite{qi2023deep} & TCSVT'24 & \textbf{\textcolor[rgb]{0,0,1}{18.61}} & 0.52 & 1.22 & 0.53 & 247.79 & 0.55\\
    & HCLR~\cite{zhou2024hclr} & IJCV'24 & 18.35 & \textbf{\textcolor[rgb]{0,0,1}{0.57}} & 1.27 & 0.53 & 82.37 & 0.46\\
    & DiffWater~\cite{guan2023diffwater} & JSTAR'24 & 13.85 & 0.26 & 1.51 & 0.51 & 267.69 & 0.59 \\
    & WF-Diff~\cite{zhao2024wavelet} & CVPR'24 & 16.04 & 0.37 & 1.41 & 0.54 & 254.07 & 0.62\\
    & CCL-Net~\cite{10814077} & TMM'25 & 10.06 & 0.14 & 1.35 & 0.48 & 209.57 & 0.70 \\
    & SS-UIE~\cite{peng2025adaptive} & AAAI'25 & 14.59 & 0.41 & 1.33 & 0.49 & 299.76 & 0.60\\
    \hline
    & \textbf{PGDiff} & \textbf{Our}  & \textbf{\textcolor[rgb]{1,0,0}{18.82}} & \textbf{\textcolor[rgb]{1,0,0}{0.62}} & \textbf{\textcolor[rgb]{1,0,0}{1.57}} & \textbf{\textcolor[rgb]{0,0,1}{0.59}}  & \textbf{\textcolor[rgb]{1,0,0}{46.77}} & \textbf{\textcolor[rgb]{0,0,1}{0.46}}\\ 
    \hline
    \end{tabular}%
    }  
  \label{tab:indoor}%
\end{table*}%

\subsection{Loss Function}
Using the maximum likelihood objective, the optimal trajectory $ x_{1:T}^* $ is found based on the ground truth image $ x_{0} $. The training objective is:
\begin{equation}
    L_{diff}=\sum_T^{i=1}\gamma_i\parallel x_i-(\mathrm{d}x_i)_{\bar{\epsilon}}-x_{i-1}^*\parallel_{1},
\end{equation}
where $ \gamma_{1},...,\gamma_{T} $ is the positive weight, $ \left(\mathrm{d}x_i\right)_{\bar{\epsilon}} $ is a Reverse-time SDE obtained from the noisy network $ \bar{\epsilon} $. $ x_{i-1}^* $ represents the ideal state obtained by reversing $ x_{i} $:
\begin{equation}
    x_{i-1}^*=\arg\min_{x_{i-1}}[-\log p(x_{i-1}|x_i,x_0)].
\end{equation}
Moreover, the enhanced RGB image $ I^* $ obtained by MEM is restricted. During training, we use $ L_1 $ loss to optimize:
\begin{equation}
    L_{rec}=\parallel I_{GT}-I^*\parallel_{1},
\end{equation}
Among them, $ I_{GT} $ is the ground truth image. Finally, the overall loss function is:
\begin{equation}
    L=L_{rec}+L_{diff}.
\end{equation}

\begin{figure*}[htbp]
    \centering    \includegraphics[width=1\linewidth]{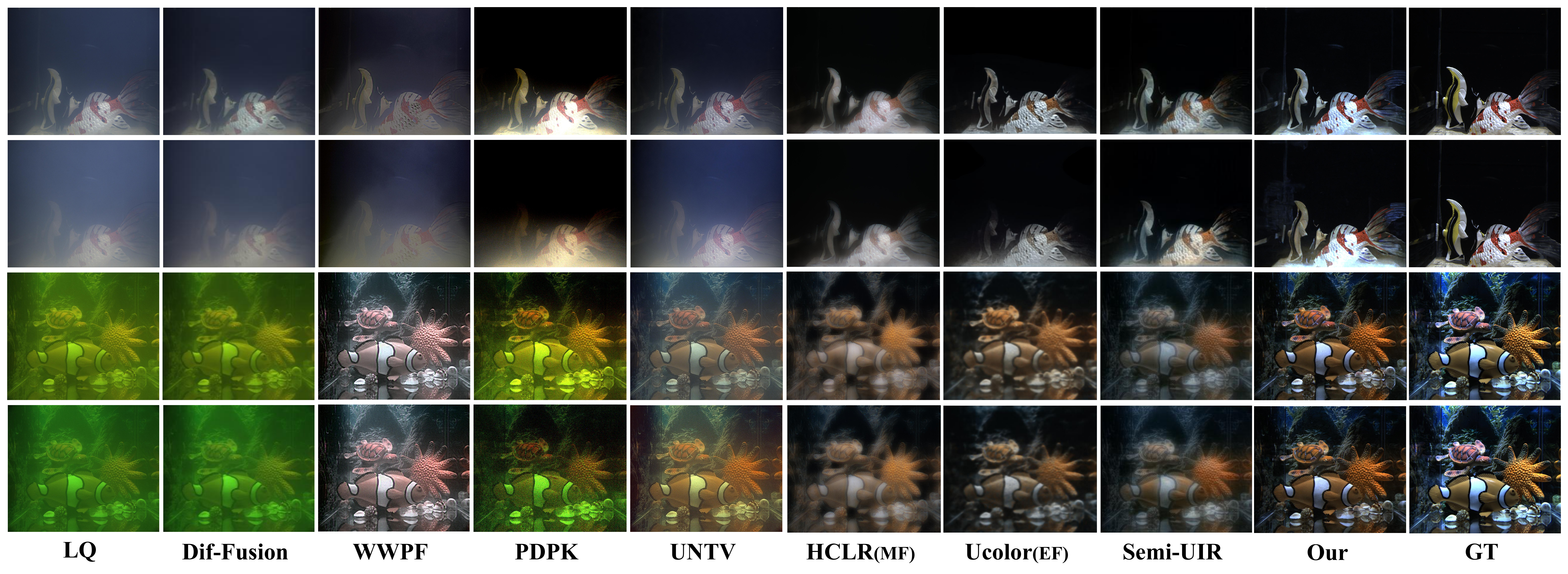}
    \caption{Results of the comparison with state-of-the-art methods on RGBP-UIE(laboratory) dataset. The first three rows and the last three rows compare the results under different turbidity and color cast conditions, respectively.}
    \label{fig:indoor}
\end{figure*}

\section{Experiments}
\subsection{Implementation Details}
The proposed network is implemented utilizing the PyTorch framework. Our model is trained using the Lion optimizer with $\beta_1=0.9$ and $\beta_2=0.999$. The network is trained for 30K iterations with batch size 8 on an NVIDIA RTX 4090 GPU. The initial learning rate was set to 3 × 10$^{-5}$and decayed to 1e-7 using a Cosine scheduler. The training data is randomly cropped to 256$\times$256 as input patches.

\subsection{Qualitative and Quantitative Evaluation}
To demonstrate the effectiveness of the proposed model, we compare it with 17 traditional and learning-based state-of-the-art (SOTA) underwater enhancement methods on the laboratory scenario, the real-world scenario from our dataset, and the UCPD dataset~\cite{DING2022}, respectively. We utilize widely recognized metrics for validation and ablation: PSNR, SSIM, FID and LPIPS serve as full reference evaluations, while UCIQE, UIQM, NIQE, and EME are employed as non-reference evaluation metrics. Note that, except NIQE, FID and LPIPS, higher scores for other metrics suggest that the predicted image is more similar to the GT or that the human visual perception is superior.

\noindent {\bf{Laboratory Scenario.}}
All methods are retrained on our proposed laboratory scenario dataset. As shown in Table~\ref{tab:indoor}, with the exception of UCIQE and LPIPS, we attain superior performance in the remaining four metrics; notably, the two reference metrics outperform the runner-up by a significant margin of 0.21 in PSNR and 0.05 in SSIM. Additionally, the FID values confirm its ability to generate realistic textures.
To ensure a fair comparison, we further extend these deep learning methods to multi-modality UIE through two fusion strategies: (i) Early Fusion (EF) involves the integration of RGB, DoLP, and AoLP as a unified dataset, which is subsequently input into the network; (ii) Middle Fusion (MF) entails utilizing the backbone to extract features of RGB and polarization prior to enhancement separately. 
We also compare two original multi-modality enhancement methods: Dif-Fusion and PIPFNet, which are RGB-thermal and polarization-thermal methods, respectively. Table~\ref{tab:multi-modal} indicates that our method continues proving superior performance. We can also observe that the extended multimodal approach does not necessarily outperform the original version due to the lack of a well-designed fusion module. While original multimodal approaches are not intended for underwater enhancement tasks, thus their effectiveness is severely restricted.

In Figure~\ref{fig:indoor}, we further present a qualitative comparison of representative methods under different turbidity and color casts. The results show that methods Dif-Fusion, PDPK, and UNTV exhibit notable color cast issues, methods HCLR, Ucolor, and Semi-UIR generate artifacts and unnatural color, while WWPF is ineffective in restoring color distribution and show low saturation. In contrast, our method effectively corrects deviations across various color casts while restoring brightness and contrast under differing turbidity levels.

\begin{figure*}[ht]
    \centering
    \includegraphics[width=1\linewidth]{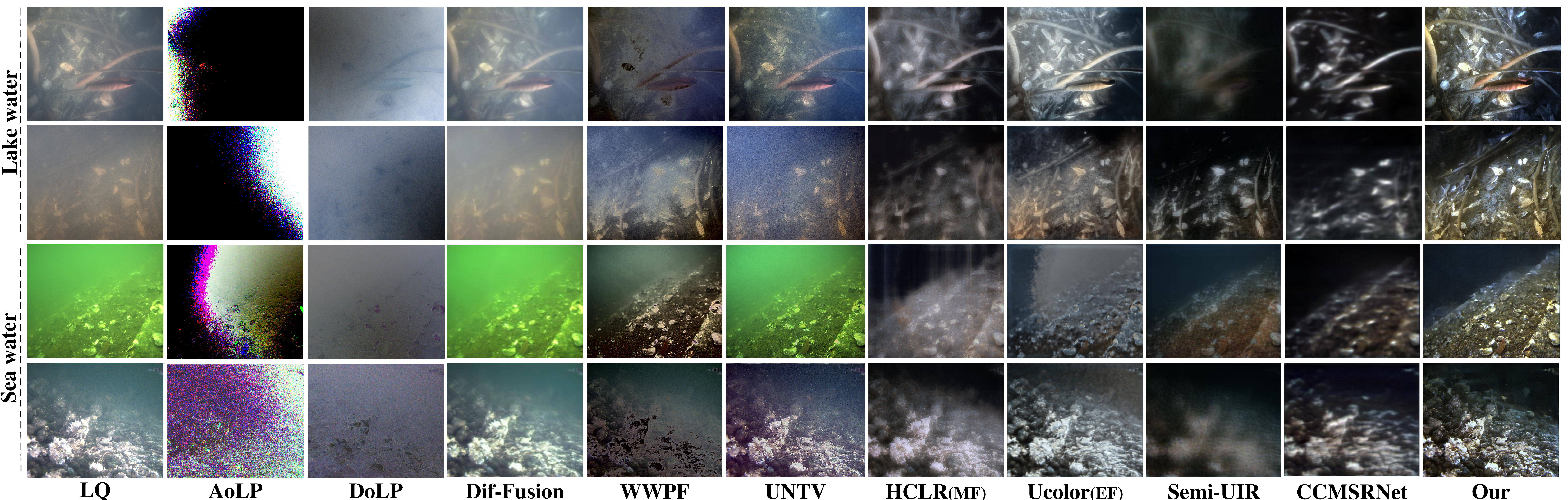}
    \caption{ Qualitative comparison of our approach against state-of-the-art UIE methods on  RGBP-UIE(Real) dataset.}
    \label{fig:outdoor_lake_visual}
\end{figure*}

\begin{table}[h]
  \small
  \renewcommand{\arraystretch}{1.1}
  \tabcolsep=0.02cm
  \caption{Quantitative comparison against SOTA multimodality enhancement methods on RGBP-UIE(laboratory) dataset. Upward or downward arrows indicate that the extended multimodal approach outperforms the original version. The first and second best results are highlighted in red and blue, respectively.}
  \centering
  \resizebox{0.5\textwidth}{!}
  {
    \begin{tabular}{l|c|c|c|c|c|l|l}
    \hline
    \textbf{Method}
    & \textbf{\thead{Fusion \\ Type}}
    & \textbf{PSNR $\uparrow$}   & \textbf{SSIM $\uparrow$}   & \textbf{UIQM $\uparrow$}    & \textbf{UCIQE $\uparrow$} & \textbf{  FID $\downarrow$}    & \textbf{LPIPS $\downarrow$}\\[1ex] \hline
    Ucolor &  & \textbf{\textcolor[rgb]{0,0,1}{18.44}} $\uparrow$ & 0.54 $\phantom{\uparrow}$ & {1.12 $\uparrow$} & {0.53 $\uparrow$}  &{ 178.07} &{  0.47 $\downarrow$}\\
    PUIE-Net &  & 17.83 $\uparrow$ & 0.55 $\uparrow$ & 1.31 $\uparrow$ & 0.52 $\uparrow$  &\textbf{ \textcolor[rgb]{0,0,1}{63.78 }} $\downarrow$ &{ \textcolor[rgb]{1,0,0}{\textbf{0.43} }$\downarrow$}\\
    U-shape & & 15.22 $\uparrow$ & 0.26 $\uparrow$ & 0.89 $\uparrow$ & 0.47 $\uparrow$  &{ 258.21 $\downarrow$} &{  0.59 }\\
    DM\_underwater &EF & 12.16 $\uparrow$ & 0.07 $\phantom{\uparrow}$ & {1.54} $\uparrow$ & 0.49 $\uparrow$  &{ 277.71 } &{  0.75 }\\
    CCMSRNet & & 18.29 $\phantom{\uparrow}$ & 0.52 $\phantom{\uparrow}$ & 1.18 $\phantom{\uparrow}$ & 0.52 $\phantom{\uparrow}$  &{ 228.77 $\downarrow$} &{  0.52 $\downarrow$}\\
    HCLR & & 18.13 $\phantom{\uparrow}$ & {0.58} $\uparrow$ & 1.23 $\phantom{\uparrow}$ & {0.53} $\uparrow$  &{ 87.50 } &{  0.47 }\\
    DiffWater &  & 12.41 $\phantom{\uparrow}$ & 0.11 $\phantom{\uparrow}$ & \textbf{\textcolor[rgb]{0,0,1}{1.55}} $\uparrow$ & 0.45 $\phantom{\uparrow}$  &{ 350.27 } &{  0.68 }\\
    WF-Diff &  & 14.21 $\phantom{\uparrow}$ & 0.45 $\uparrow$ & 1.50 $\uparrow$ & 0.51 $\phantom{\uparrow}$  &{ 270.59 } &{  0.61 }\\
    CCL-Net & & 10.59 $\uparrow$ & 0.14 $\phantom{\uparrow}$ & 1.46 $\uparrow$ & 0.54  $\uparrow$ & { 229.68 } &{  0.74 } \\
    SS-UIE &  & 14.49 $\phantom{\uparrow}$ & 0.43 $\uparrow$ & 1.27 $\phantom{\uparrow}$ & 0.48 $\phantom{\uparrow}$  &{ 269.00 $\downarrow$} &{  0.58 $\downarrow$}\\
    \hline
    Ucolor & & 17.67 $\uparrow$ & 0.56 $\uparrow$ & 1.07 $\phantom{\uparrow}$ & 0.52 $\uparrow$  & { 175.11} &{  0.48 $\downarrow$}\\
    PUIE-Net & & 18.38 $\uparrow$ & 0.51 $\uparrow$ & 1.25 $\phantom{\uparrow}$ & \textbf{\textcolor[rgb]{0,0,1}{0.54}} $\uparrow$  &{ 73.82 } $\downarrow$ &{  0.49 }\\
    U-shape & & 16.29 $\uparrow$ & 0.31 $\uparrow$ & 1.02 $\uparrow$ & 0.51 $\uparrow$  &{ 231.7 }   $\downarrow$ &{  0.55 }\\
    DM\_underwater &MF & 11.73 $\uparrow$ & 0.11 $\uparrow$ & 1.49 $\phantom{\uparrow}$  & 0.46 $\phantom{\uparrow}$  &{ 296.38} &{  0.69 }\\
    CCMSRNet & & 17.85 $\phantom{\uparrow}$ & 0.46 $\phantom{\uparrow}$ & 1.17 $\phantom{\uparrow}$ & 0.51 $\phantom{\uparrow}$  &{ 228.11 $\downarrow$} &{  0.53 }\\
    HCLR &  & 18.41 $\uparrow$ & \textbf{\textcolor[rgb]{0,0,1}{0.58}} $\uparrow$ & 1.21 $\phantom{\uparrow}$ & {0.53} $\uparrow$  &{ 87.91 } &{  0.46 }\\
    CCL-Net &  & 11.09 $\uparrow$ & 0.14 $\phantom{\uparrow}$ & 1.48 $\uparrow$ & 0.53 $\uparrow$ & { 288.27 } &{  0.72 }\\
    SS-UIE &  & 14.75 $\uparrow$ & 0.43 $\uparrow$ & 1.32 $\phantom{\uparrow}$ & 0.47 $\phantom{\uparrow}$ &{ 283.03 $\downarrow$} &{  0.58 $\downarrow$}\\
    \hline
    Dif-Fusion~\cite{yue2023dif} & -- & 14.91 $\phantom{\uparrow}$ & 0.24 $\phantom{\uparrow}$ & 0.83 $\phantom{\uparrow}$ & 0.47 $\phantom{\uparrow}$  &{ 124.73 } &{  0.53 }\\
    PIPFNet~\cite{li2024polarized}  &  & 13.52 $\phantom{\uparrow}$ & 0.11 $\phantom{\uparrow}$ & 0.79 $\phantom{\uparrow}$ & - $\phantom{\uparrow}$  &{ 193.58 } &{  0.81 }\\
    \hline
    \textbf{PGDiff} &\textbf{Our} & \textbf{\textcolor[rgb]{1,0,0}{18.82}} $\phantom{\uparrow}$ & \textbf{\textcolor[rgb]{1,0,0}{0.62}} $\phantom{\uparrow}$ & \textbf{\textcolor[rgb]{1,0,0}{1.57}} $\phantom{\uparrow}$ & \textbf{\textcolor[rgb]{1,0,0}{0.59}} $\phantom{\uparrow}$  &\textbf{ \textcolor[rgb]{1,0,0}{46.77 }}  &\textbf{  \textcolor[rgb]{0,0,1}{  0.46 }}\\
    \hline
    \end{tabular}%
  }
  \label{tab:multi-modal}%
\end{table}%


\noindent {\bf{Real-World Scenario.}}
To validate the strong consistency between the simulated data and the real data, as well as the generalizability of our method, we further present qualitative and quantitative comparisons of various UIE methods in real scenarios within our dataset. Table~\ref{tab:read_comparison} indicates the proposed method offers SOTA UIE performance. In particular, our method outperforms the runner-up by 1.52 in EME. We also provide a visual comparison of the enhancement results for images captured in freshwater lakes and seawater. Figure~\ref{fig:outdoor_lake_visual} shows that only our method achieves optimal brightness and contrast without artifacts or color casts, demonstrating robustness to diverse water conditions. 

\begin{figure*}
    \centering
    \includegraphics[width=1\linewidth]{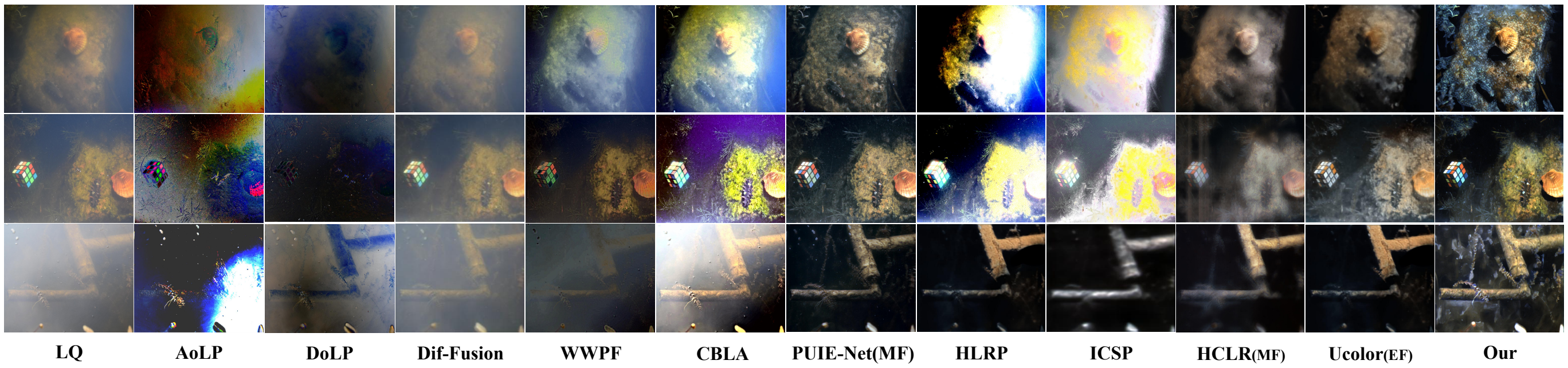}
    \caption{Comparison results with the latest method on UCPD dataset.}
    \label{fig:ucpd_visual}
    \vspace{-0.55cm}
\end{figure*}
\par
\begin{table}[htbp]
  \small    
  \renewcommand{\arraystretch}{1.1}
  \tabcolsep=0.02cm
  \caption{Quantitative comparison of SOTA enhancement methods on UCPD~\cite{DING2022} dataset and RGBP-UIE(Real) dataset. Since PIPFNet processes grayscale polarized images, we do not calculate its UCIQE metric.}
  \centering
    \resizebox{0.47\textwidth}{!}{
    \begin{tabular}{l|cccc|cccc}
    \hline
    \multirow{2}*{\textbf{Model}}
    \multirow{2}*{} & \multicolumn{4}{c|}{\textbf{UCPD}} & \multicolumn{4}{c}{\textbf{ RGBP-UIE(Real) }} \\ \cline{2-9} 
    & \textbf{\scriptsize{UIQM}}
    & \textbf{\scriptsize{UCIQE}}
    & \textbf{\scriptsize{NIQE}}    
    & \textbf{\scriptsize{EME}} 
    & \textbf{\scriptsize{UIQM}}    
    & \textbf{\scriptsize{UCIQE}}   
    & \textbf{\scriptsize{NIQE}}    
    & \textbf{\scriptsize{EME}} \\ 
    \hline
    Ucolor & 1.01 & 0.51 & 7.15 & 4.99 & 1.02 & 0.51 & 5.39 & 5.41 \\
     HLRP  & \textbf{\textcolor[rgb]{0,0,1}{1.58}} &\textbf{\textcolor[rgb]{1,0,0}{0.63}} & 4.98 & {5.22} & \textbf{\textcolor[rgb]{1,0,0}{1.55}} &0.51 & 4.48 & 7.14 \\
    UNTV  & 1.07 & 0.51 & 4.71 & 4.65 & 1.27 & 0.52 & 5.24 & 8.95 \\
    WWPF  & 1.13 & 0.47 & {4.12} & 5.34 & 1.28 & 0.46 & 6.13 & 7.30 \\
    ICSP & 1.11 & 0.45 & 6.04 & 3.23 & 1.23 & 0.43 & 5.34 & 3.49 \\
    CBLA& 1.27 & \textbf{\textcolor[rgb]{0,0,1}{0.61}} & 4.34 & 6.88 & 1.38 & \textbf{\textcolor[rgb]{1,0,0}{0.61}} & \textbf{\textcolor[rgb]{1,0,0}{3.72}} & 10.60 \\
    CCMSRNet  & 1.11 & 0.51 & 6.96 & 6.37 & 1.25 & 0.49 & 7.21 & 8.15 \\
    PUIE-Net(MF)  & {1.21} & 0.52 & \textbf{\textcolor[rgb]{0,0,1}{4.01}} & \textbf{\textcolor[rgb]{0,0,1}{8.12}} & 1.45 & {0.51} & \textbf{\textcolor[rgb]{0,0,1}{4.06}} & {10.19} \\
    U-shape(MF)  & 1.01 & 0.47 & {5.65} & 4.22 & 1.18 & 0.48 & 6.50 & 6.69 \\
    DM(EF) & 1.51 & 0.43 & 12.03 & 6.25 & 1.10 & 0.44 & 10.85 & \textbf{\textcolor[rgb]{0,0,1}{10.91}} \\
    HCLR(MF)  & 0.86 & 0.51 & 5.91 & 2.79 & 0.96 & 0.51 & 6.94 & 3.81 \\
    DiffWater(EF)  & 1.45 & 0.45 & 5.89 & 6.84 & 1.05 & 0.45 & 5.61 & 8.86 \\
    WF-Diff  & 1.28 & 0.54 & 6.77 & 6.83 & 1.24 & {0.56} & 6.56 & 6.74 \\
    CCL-Net(MF)  & 1.19 & 0.58 & 16.82 & 5.04 & \textbf{\textcolor[rgb]{0,0,1}{1.49}} & 0.50 & 6.77 & 5.98 \\
    SS-UIE(MF)  & 1.28 & 0.46 & 4.98 & 6.35 & 1.30 & 0.46 & 4.66 & 6.57 \\
    Dif-Fusion & 0.62 & 0.44 & 4.69 & 2.19 & 1.36 & 0.51 & 6.87 & 7.85\\
    PIPFNet& 0.72 & -  & \textbf{\textcolor[rgb]{1,0,0}{3.75}} & 3.37 & 0.71  & - & 4.36 & 3.08 \\\hline
    \textbf{Our} & \textbf{\textcolor[rgb]{1,0,0}{1.68}} & {0.51} & {5.65} & \textbf{\textcolor[rgb]{1,0,0}{10.18}} &  {1.37} & \textbf{\textcolor[rgb]{0,0,1}{0.56}} & {5.62} & \textbf{\textcolor[rgb]{1,0,0}{12.43}} \\
    \hline
    \end{tabular}%
    }
  \label{tab:read_comparison}%
\end{table}%

\noindent{\bf{UCPD Dataset.}}
UCPD collects RGB and polarization data by placing objects with different surface materials and shapes in the water, such as plastic Rubik's cubes and metal boxes, ensuring the diversity of image content. As illustrated in Table~\ref{tab:read_comparison}, our proposed method demonstrates superior performance in UIQM and EME metrics while also yielding competitive results in the UCIQE and NIQE. HLRP and PIPFNet display superior performance on metrics UCIQE and NIQE, respectively; however, their predicted enhancement results exhibit significantly greater noise compared to ours in Figure~\ref{fig:ucpd_visual}. This is because the UCIQE may exhibit bias towards specific aspects, failing to represent the restored image's authentic visual quality adequately~\cite{huang2023contrastive}.


\subsection{Application to Downstream Vision Tasks}
To validate the effectiveness of the proposed PGDiff, we further evaluate it on two representative downstream tasks: underwater image segmentation and depth map estimation.

\begin{figure}
    \centering
    \includegraphics[width=1\linewidth]{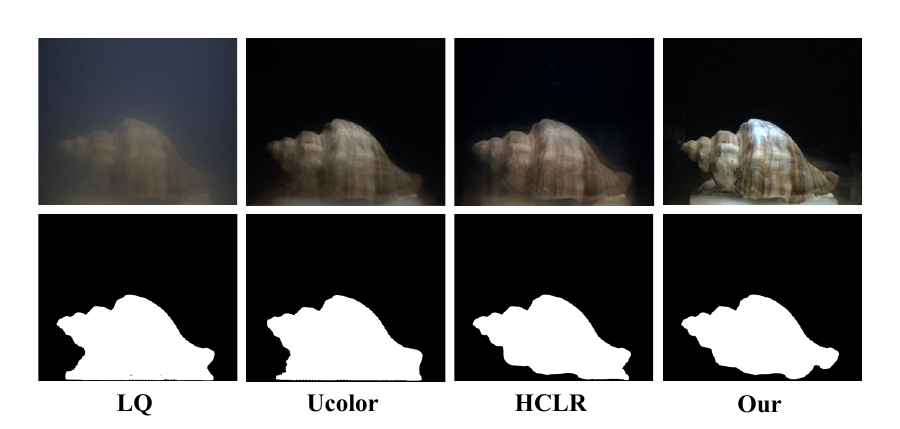}
    \caption{Application samples of underwater image segmentation.}
    \label{fig:segment_visual}
    \vspace{-0.2cm}
\end{figure}

\noindent{\bf{Underwater Image Segmentation.}}
Underwater image segmentation involves dividing an image into non-overlapping homogeneous regions based on the characteristics of different areas within the image.
We employ the foundation model SAM~\cite{kirillov2023segment} to evaluate performance on semantic segmentation. To ensure fairness, all methods are tested with the same prompt as input to SAM. As shown in Figure~\ref{fig:segment_visual}, our method delivers the most favorable enhancement results, thereby improving segmentation accuracy and completeness.

\begin{figure}[tp]
    \centering
    \includegraphics[width=1\linewidth]{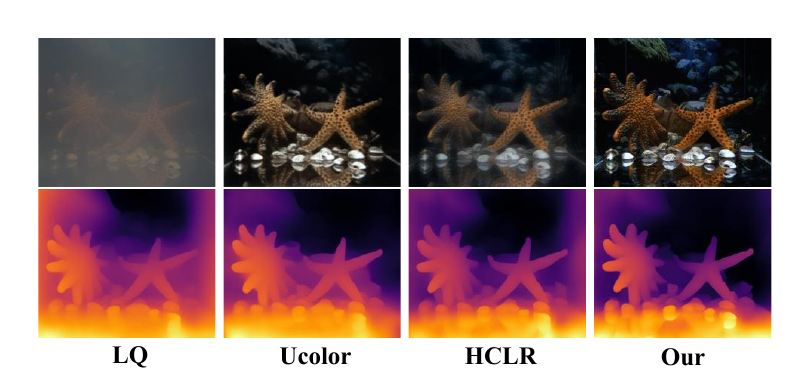}
    \caption{Application samples of underwater depth map estimation.}
    \label{fig:depth_visual}
\end{figure}

\noindent{\bf{Underwater Depth Map Estimation.}}
Underwater image depth map estimation refers to the process of inferring the distance information of each point in a scene relative to the imaging device based on texture features and object contour features in the image, and generating a depth map that represents the three-dimensional structure of the scene. This provides critical spatial geometric information for tasks such as three-dimensional reconstruction of underwater scenes, target localization, and motion navigation. We use the Depth anything~\cite{yang2024depth} to evaluate performance on depth maps estimation. Depth Anything is a monocular depth estimation model that achieves high-precision depth estimation for diverse scenes. As shown in Figure~\ref{fig:depth_visual}, our method improves depth estimation, capturing finer details and enhancing scene interpretation.

\subsection{Ablation Study}
\noindent {\bf{Impact of Polarization Cues.}}
To verify the contribution of polarization cues to this work, we utilize only RGB as input, and the associated mutual enhancement module and polarization guidance module are removed. As shown in Table~\ref{tab:ablation} \#\textit{A}, the enhancement performance significantly declines across all metrics when DoLP and AoLP are not employed as input, with PSNR, SSIM, UIQM,  and UCIQE scores decreasing by 2.18, 0.13, 0.14, and 0.01, respectively. The results suggest the effectiveness of polarization modality holds promise for UIE.

\begin{table}[tbp!] 
\small
  \renewcommand{\arraystretch}{1.1}
  \tabcolsep=0.05cm
  \caption{Ablation study with MEM and PGDM on RGBP-UIE (laboratory) dataset. $A$2$B$ means the modality of $A$ is enhanced by $B$.}
  \centering
    \resizebox{0.475\textwidth}{!}{
    \begin{tabular}{c|c|cccc}
    \hline
    \makebox[0.03\textwidth][c] {\#} & \makebox[0.15\textwidth][c]{\textbf{Networks}}  & \textbf{PSNR $\uparrow$}    & \textbf{SSIM $\uparrow$}   & \textbf{UIQM $\uparrow$}    & \textbf{UCIQE $\uparrow$} \\ \hline
    \textit{A} & Input RGB only  & 16.64 & 0.49 & 1.43 & 0.58   \\
    \textit{B} & $w/o$ MEM \& P$^*$  & 17.17 & 0.56 & 1.50 & 0.56 \\
    \textit{C} & $w/o$ P$^*$ & 18.70 & 0.60 & 1.55 & 0.56 \\
    \textit{D} & MEM $w/o$ P2I & 18.27 & 0.55 & 1.53 & 0.58 \\
    \textit{E} & MEM $w/o$ I2P & 15.93 & 0.48 & 1.53 & 0.55 \\
    \textit{F} & $w/o$ $L_{diff}$ & 18.01 & 0.59 & 1.52 & 0.57 \\
    \hline
    \textit{G} & Ours & \textbf{18.82} & \textbf{0.62} & \textbf{1.57} & \textbf{0.59} \\
    \hline
    \end{tabular}%
    }
  \label{tab:ablation}%
\end{table}%

\begin{figure}[htbp]
    \centering
    \includegraphics[width=1\linewidth]{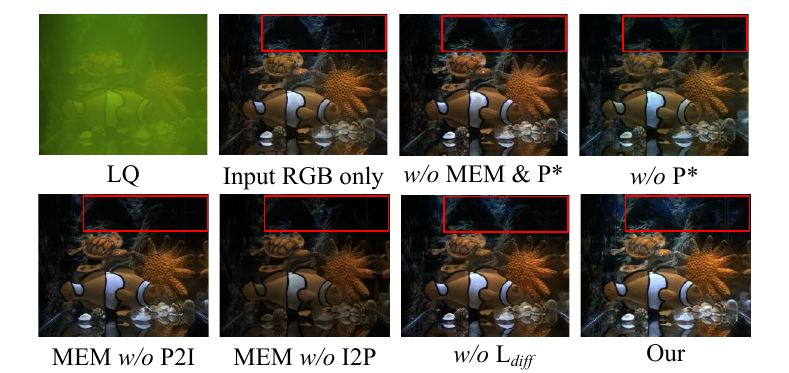}
    \caption{Visual comparison of the ablation study sampled from the RGBP-UIE (laboratory) dataset.}
    \label{fig:loss_visual}
\end{figure}

\noindent {\bf{Impact of Key Components.}}
The proposed MEM (consisting of P2I, I2P, and $L_{diff}$, where$A$2$B$ means the modality of $A$ is enhanced by $B$) and PGDM are the two key components in our approach. The core of PGDM is the introduction of polarization cues $P^*$. To verify their effectiveness, we modify the original model by dropping each of the components and retraining the modified models. Correspondingly, we obtain five retrained models: (i) without MEM and $P^*$; (ii) without $P^*$; Inside MEM, (iii) without P2I; (iv) without I2P; and (v) without $L_{diff}$.  The corresponding experimental results are shown in the rows from \#\textit{B} to \#\textit{F} of Table~\ref{tab:ablation}. We can see that the proposed components all contribute to the enhanced performance of our network. It is notable that removing the I2P branch has the most considerable impact on performance. This suggests that incorporating polarization cues into the self-attention scheme is critical for enhancing RGB features, which can significantly improve visual feature representation.As shown in Figure~\ref{fig:loss_visual}, the enhanced results of the complete model have the best PSNR, can restore more detailed features, and achieve the best visual effects.
\begin{figure}
    \centering
    \includegraphics[width=1\linewidth]{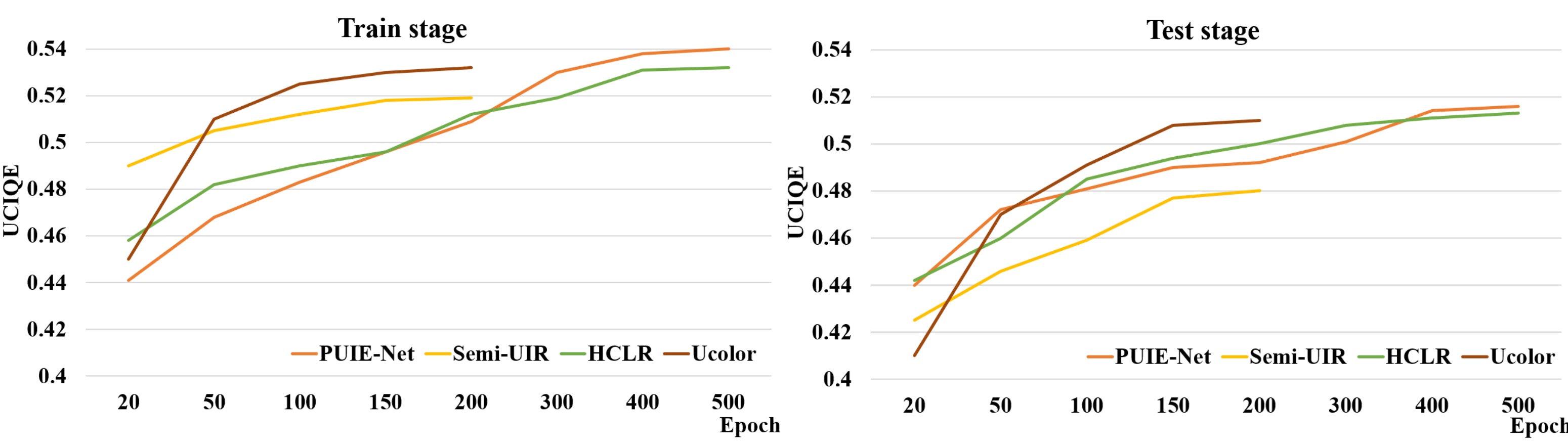}
    \caption{UCIQE scores of different methods with official configurations during training and testing.}
    \label{fig:overfitting}
\end{figure}

\begin{table}[ht]
  \small    
  \renewcommand{\arraystretch}{1.1}
  \tabcolsep=0.05cm
  \caption{Performance comparison on RGBP-UIE(Real) dataset.}
  \centering
    \resizebox{0.475\textwidth}{!}{
    \begin{tabular}{c|cccc|cccc}
    \hline
    \multirow{2}*{\textbf{Dataset}}
    \multirow{2}*{} & \multicolumn{4}{c|}{\textbf{HCLR}} & \multicolumn{4}{c}{\textbf{PUIE-Net}} \\ \cline{2-9} 
    & \textbf{\scriptsize{UIQM}}    
    & \textbf{\scriptsize{UCIQE}}   
    & \textbf{\scriptsize{NIQE}}    
    & \textbf{\scriptsize{EME}} 
    & \textbf{\scriptsize{UIQM}}    
    & \textbf{\scriptsize{UCIQE}}   
    & \textbf{\scriptsize{NIQE}}    
    & \textbf{\scriptsize{EME}} \\ 
    \hline
    UIEB~\cite{8917818} & 0.89 & 0.48  & 6.21 & 3.11 & 0.83 & 0.53 & 5.51 & 3.22 \\\hline
    EUVP~\cite{9001231} & 0.90 & 0.45  & 6.22 & \textbf{4.26} & 0.83  & \textbf{0.53} & 4.81 & 2.61 \\\hline
    \textbf{ \thead{RGBP-UIE \\ (laboratory) } } & \textbf{0.93} & \textbf{0.51} & \textbf{6.07} & 3.68 & \textbf{1.45} & 0.51 & \textbf{4.06} & \textbf{10.19} \\
    \addlinespace[0.01em]
    \hline
    \end{tabular}%
    }
  \label{tab:UIEB}%
\end{table}%

\begin{figure}[!htbp]
    \centering
    \includegraphics[width=1\linewidth]{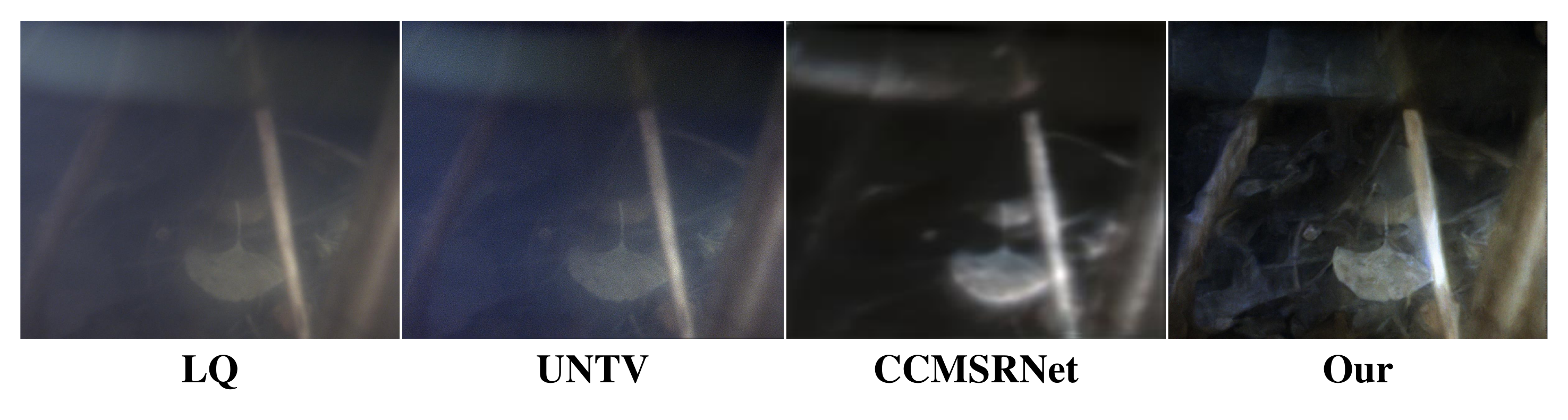}
    \caption{The case of failure.}
    \label{fig:5}
\end{figure}
\begin{figure}[ht]
\vspace{0.3cm}
    \centering
    \includegraphics[width=1\linewidth]{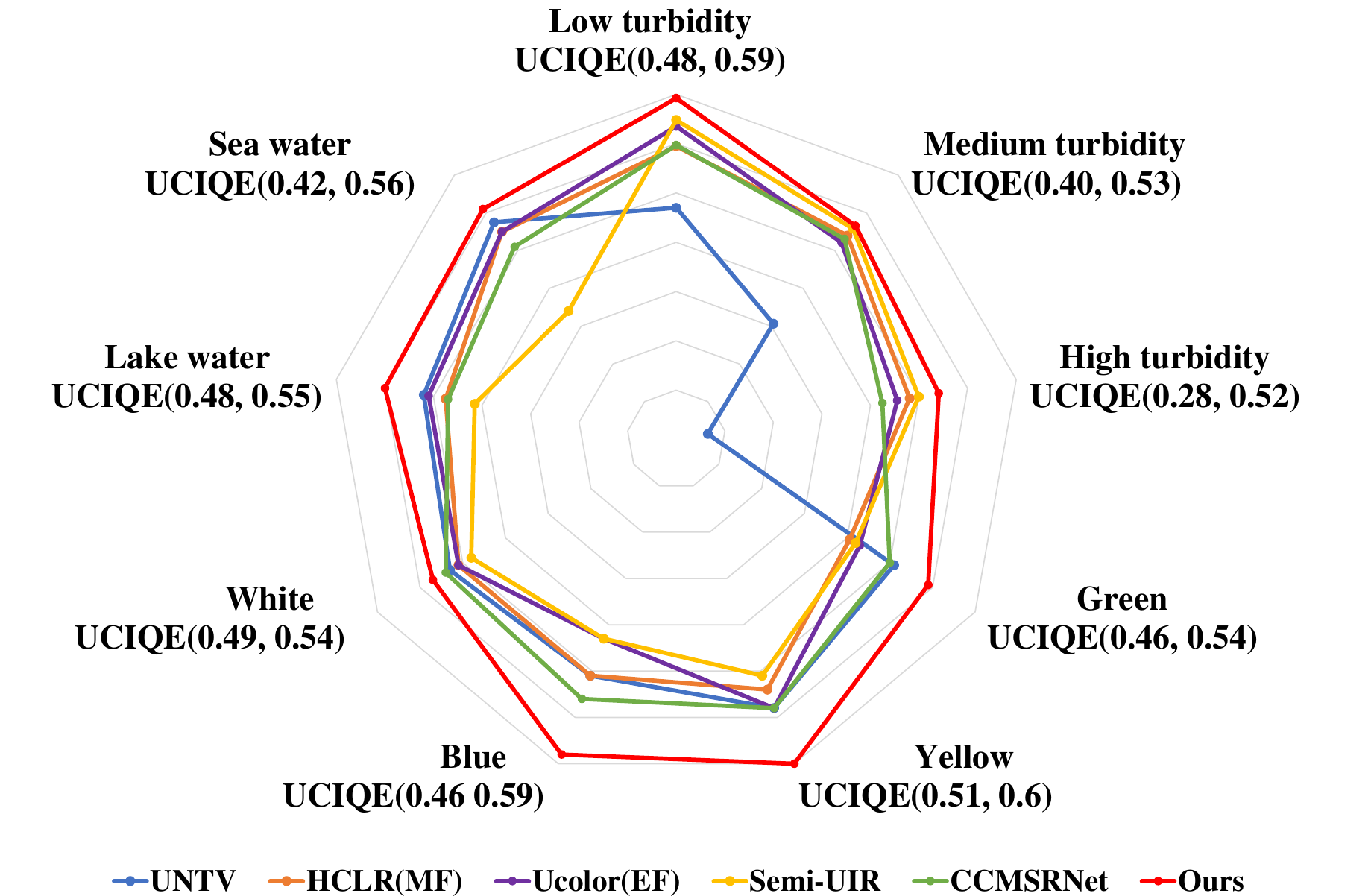}
    \caption{Performance comparison of the top five methods under nine different attributes.}
    \label{fig:attributes}
\end{figure}

\noindent {\bf{Impact of RGBP-UIE Generalization.}}
A pertinent concern is whether the comparatively little size of our dataset RGBP-UIE will restrict generalization capabilities and result in overfitting. We thus compare the training curves of the four methods on the laboratory scenario dataset with the test curves on the real-world scenario dataset. Figure~\ref{fig:overfitting} shows that both the training and test curves progressively ascend and stabilize, with no significant disparity between training and test performance, indicating that these methods do not exhibit overfitting. We further compare on real-world scenario datasets after training on three different datasets, Table~\ref{tab:UIEB} shows that our RGBP-UIE exhibits superior generalization ability in real-world scenes.

\noindent {\bf{Impact of Attributes.}}
Our collected dataset can be categorized into various subsets according to color cast, turbidity, and type of water body. We thus conduct a comparative analysis of our method against the top five methods across various challenging attributes. Figure~\ref{fig:attributes} shows that our approach fares best in all conditions, signifying its strong robustness.

\subsection{Limitations.}
Although our method is effective in enhancing the color and contrast of underwater images, it still has some limitations. Under extremely harsh conditions with high turbidity, our method and other existing advanced methods may not be able to achieve the best results, which may lead to a darkened and distorted restored scene, as shown in Figure~\ref{fig:5}. Therefore, this is the focus of our future work to improve the method. Moreover, the proposed RGBP-UIE dataset is relatively small in scale. Nevertheless, it remains the largest publicly available underwater image enhancement dataset with integrated polarization information. Experimental results show that it effectively supports model training and verifies the generalization ability of our method. Future work will collect multimodal underwater datasets with polarization from diverse regions and depths to further enrich and refine this resource.

\section{Conclusion}
In this paper, we introduce a novel coarse-to-fine deep learning framework specifically designed to address the complex degradation issues inherent in underwater image restoration. This proposed framework effectively leverages the complementary information contained within conventional RGB intensity images and linear polarization priors through a meticulously designed cross-modal fusion strategy. In addition, we additionally collect and construct a comprehensive, pixel-aligned RGB-Polarization underwater dataset. Extensive qualitative and quantitative experiments validate that our proposed method significantly outperforms existing state-of-the-art approaches in underwater image enhancement tasks. Furthermore, rigorous ablation studies comprehensively demonstrate the validity and individual effectiveness of each core contribution within our architecture.

\bibliographystyle{IEEEtran}
\bibliography{reference}{}

\end{document}